\documentclass{article}

\usepackage[nonatbib, position, final]{neurips_2026}

\usepackage[utf8]{inputenc} 
\usepackage[T1]{fontenc}    
\usepackage{hyperref}       
\usepackage{url}            
\usepackage{booktabs}       
\usepackage{amsfonts}       
\usepackage{nicefrac}       
\usepackage{microtype}      
\usepackage{xcolor}         
\usepackage{amsmath, mathtools}
\usepackage{amssymb}
\usepackage{tabularx}
\usepackage{longtable}
\usepackage{array}
\usepackage{wrapfig}
\usepackage{subfig}
\usepackage{comment}
\usepackage{booktabs} 
\usepackage{longtable} 
\usepackage{array} 
\usepackage{ragged2e}
\usepackage{mdwlist}
\title{Towards Inferential Theory of Learning for Formalizing Agentic AI Systems}
\title{Inferential Theory of Learning must be Extended and Adopted for Deployed Foundation Models}
\title{Inferential Theory of Learning as a Framework for Test-Time Computation in Foundation Models}

\author{%
  Mohit~Prabhushankar \\
  Electrical and Computer Engineering\\
  Georgia Institute of Technology\\
  Atlanta, GA 30308 \\
  \texttt{mohit.p@gatech.edu}
  \And
  Ghassan~AlRegib\\
  Electrical and Computer Engineering\\
  Georgia Institute of Technology\\
  Atlanta, GA 30308 \\
  \texttt{alregib@gatech.edu} \\
}

\begin{document}

\onecolumn 
\begin{basedescript}{\desclabelstyle{\pushlabel}\desclabelwidth{6em}}
{
\item[\textbf{Citation}]{ M. Prabhushankar and G. AlRegib, "Inferential Theory of Learning as a Framework for Test-Time Computation in Foundation Models," in Proc. Adv. Neural Inf. Process. Syst. (NeurIPS), 2026.}

\item[\textbf{Bibtex}]@inproceedings{prabhushankar2026itl,\\
  author = {Prabhushankar, Mohit and AlRegib, Ghassan},\\
  title = {{Inferential Theory of Learning as a Framework for Test-Time Computation in Foundation Models}},\\
  booktitle = {40th Conference on Neural Information Processing Systems (NeurIPS 2026), Position Paper Track},\\
  year = {2026},\\
  url = {\url{https://openreview.net/attachment?id=zuBABOLynT\&name=pdf}}
}

\item[\textbf{Review}]{Data of Submission : May 2026 \\ Date of Revision : July 2026 \\ Date of Accept: Sept 2026}

\item[\textbf{Github}]{\url{https://github.com/olivesgatech/awesome-inferential-theory-of-learning}}

\item[\textbf{Copyright}]{\textcopyright\ This author accepted manuscript is deposited under a Creative Commons Attribution Non-commercial 4.0 International (CC BY-NC) licence. This means that anyone may distribute, adapt, and build upon the work for non-commercial purposes, subject to full attribution. If you wish to use this manuscript for commercial purposes, \href{https://marketplace.copyright.com/rs-ui-web/mp}{please visit Marketplace.}}

\item[\textbf{Contact}]{\{mohit.p, and alregib\}@gatech.edu \\ \url{https://alregib.ece.gatech.edu/}}

\item[\textbf{Corresponding author}]{alregib@gatech.edu}

\item[\textbf{Acknowledgment}]{The work is supported by the Franklin Foundation through the John and Marilu McCarty Chair Professorship and by the ML4Seismic Consortium at Georgia Tech.}
}
\end{basedescript}

\newpage

\maketitle

\begin{abstract}
Foundation models are billion-parameter neural networks that are trained under statistical learning principles to reason inductively regarding multifarious tasks at inference. However, foundation models are increasingly deployed in settings where the statistical principles that they were trained on may not hold. During deployment, users intervene in these systems' functionality through prompts, instructions, demonstrations, analogies, retrieval, tool calls, memory, verification, search, and multi-step reasoning. These operations change the effective knowledge state available at inference time, all of which are not well described by induction alone. This paper argues that Michalski’s Inferential Theory of Learning (ITL) provides a useful conceptual basis for describing deployed foundation models as multistrategy, goal-directed inference systems. In ITL, learning is modeled as the transformation of knowledge through transmutations such as generalization, specialization, abstraction, concretion, association, discrimination, explanation, derivation, reformulation, insertion, deletion, replication, and sorting. We reinterpret these classical transmutations in the context of modern test-time computation techniques, showing that the functionality of reasoning models, intelligent prompting, retrieval-augmented generation, tool use, memory, and agentic search can be understood as transmutation programs over knowledge states. We then identify limitations of classical ITL for contemporary machine learning and propose a probabilistic extension in which transmutations are stochastic operators selected under uncertainty and cost. Finally, we connect this view to a system-level information bottleneck principle, quantifying the new knowledge that is acquired during the inference process. The resulting framework positions ITL as a bridge between statistical learning, symbolic reasoning, abductive explanations, prompting, and agentic foundation models.
\end{abstract}

\section{Introduction}

Statistical Learning Theory (SLT)~\cite{bousquet2003introduction} has provided the necessary computational framework for training traditional machine learning models, all the way from simple perceptrons to billion-parameter foundation models. Given a feasible objective, SLT allows a risk-minimization framework that estimates the most likely parameters that describe the data. While traditional risk-minimization frameworks directly optimize against task-specific objectives, modern methods have adopted pretext task-based objectives that learn transferable representations~\cite{bengio2013representation}. This representation transfer has led to the emergence of large-scale foundation models~\cite{bommasani2021opportunities} which are used as task-agnostic representation encoders. The premise of these models is that the learned representations encompass sufficient knowledge which is adapted for downstream applications by learning task-specific decoders. 

Inference of this form is inductive. Inference based on induction provides a conclusion with uncertainty which allows for speculation regarding cause~\cite{bousquet2003introduction}. The assumption in SLT that allows inductive inference is that training and testing data are independently drawn from identical distributions. However, this assumption may break when considering deployed foundation models. Users interact with foundation models via prompting. Prompts may take multifarious forms including questions, demonstrations, analogies, system prompts, and external knowledge base among others. Aside from prompt interactions, inference via induction is also sensitive to train-test distributional shifts. These shifts may occur due to simple perturbations~\cite{hendrycks2019benchmarking}, environmental challenges~\cite{Temel2017_CURETSR}, acquisition-subject uniqueness~\cite{kaviani2025hierarchical}, longitudinal data collection~\cite{prabhushankar2022olives}, and adversaries~\cite{goodfellow2014explaining} among others. 

This creates a theoretical and functional gap between trained and deployed foundation models. When no parameter updates are permissible at test-time, SLT lacks the framework to describe necessary operations. In this paper, we consider Michalski's inferential theory of learning (ITL)~\cite{michalski1993inferential} to bridge this gap. ITL posits that inference must not be confined to only induction. Instead, inference must be treated as a multi-strategy scheme, specifically utilizing deduction, induction, and abduction as the inferential strategies. Deduction is well studied through formal methods~\cite{Batra2013FORMALMB} and expert systems~\cite{jackson1985introduction}. Abductive reasoning was formalized by Charles Sanders Peirce~\cite{peirce1931collected}. Peirce described abduction as a reasoning process from effect to cause~\cite{paul1993approaches}. In contrast, induction conjectures general laws from particular instances. Peirce further connected induction and abduction by stating that \emph{Induction is an argument which sets out from a hypothesis, resulting from previous Abduction}. 

\begin{wrapfigure}{l}{0.5\textwidth}
\begin{center}
\includegraphics[width=0.95\linewidth]{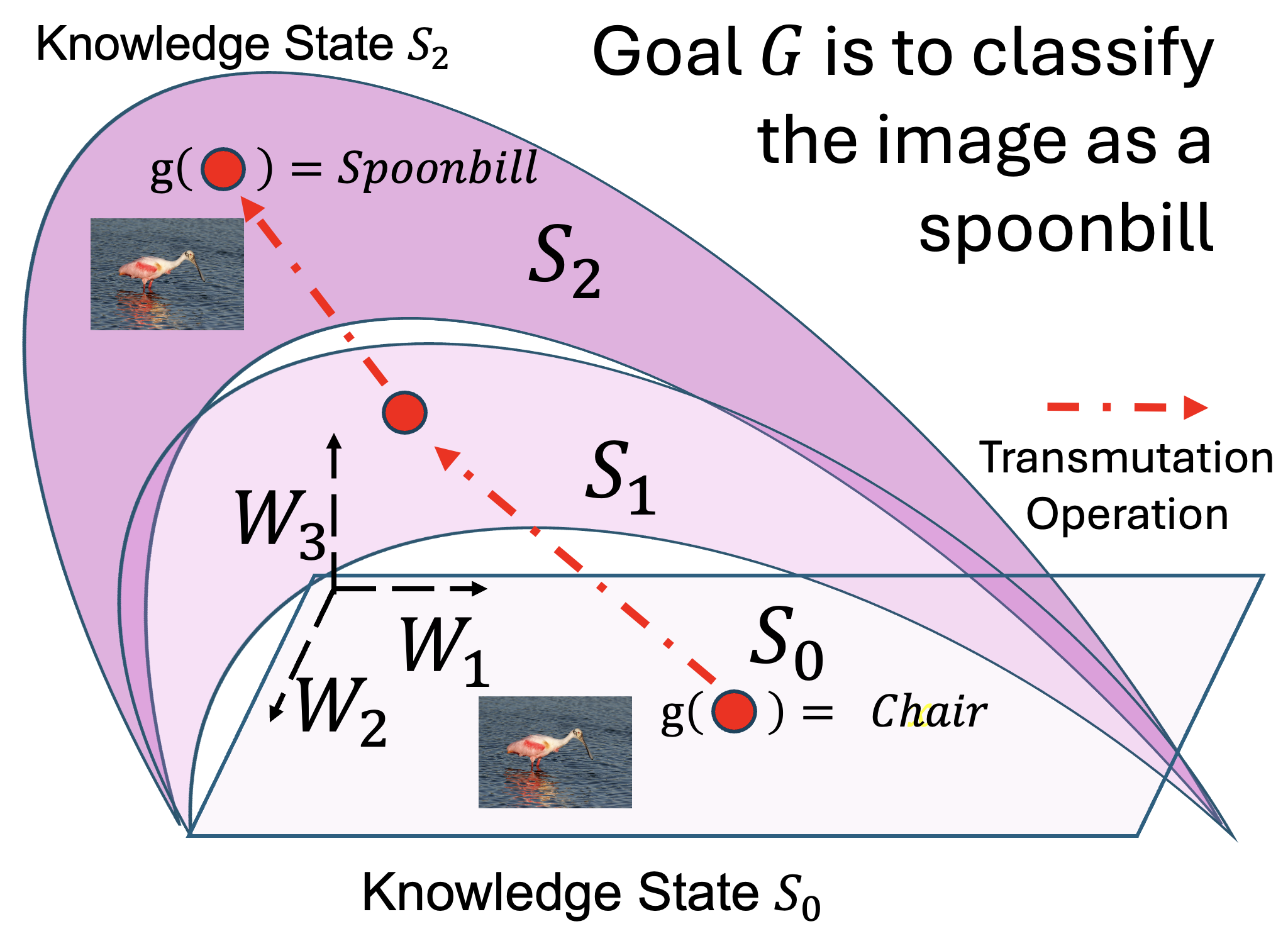}
\end{center}
   \caption{Knowledge space transmutation.}
\label{fig:Concept}
\end{wrapfigure}

Consider some initial knowledge state $S_0$ in Figure~\ref{fig:Concept} for the application of classification. ITL is defined as a goal-directed search whose purpose is to \emph{transmute} $S_0$ to obtain a new knowledge space $S_2$ where the goal is satisfied. Given an image of a spoonbill (red dot) in Figure~\ref{fig:Concept}, some function $g(\cdot)$ acts on it to classify it as a chair. Since the goal is not satisfied, $S_0$ transmutes to $S_1$ and into $S_2$ where the same function $g(\cdot)$ correctly predicts spoonbill. Note that the trajectory of the knowledge space and the transmutation operations themselves act as features for any task that may be solved in the future. In modern machine learning terminology, a quantifiable change between $S_0$ and $S_2$ is indicative of the true label, rather than the projection at $S_2$ by itself. \emph{Learning} in ITL is choosing the right set of transmutation operations that accomplish the change. Michalski's classical ITL framework~\cite{michalski1994itl} instantiated these transmutations as semantic operations that include generalization/specialization, abstraction/concretion, association/disassociation, similization/dissimilization, characterization/discrimination, explanation/prediction, derivation/reformulation/randomization, insertion/deletion, replication/destruction, and sorting/unsorting (Table~\ref{tab:classical_itl_transmutations}). Unlike SLT that parametrically models the knowledge space, ITL's modeling is over the operators that perform transmutations on a given knowledge space. 

Section~\ref{sec:Applications_ITL} describes the classical transmutation operations from Michalski's original framework. We show that these transmutations provide the necessary taxonomy to study modern test-time compute techniques for foundation models in reasoning, intelligent prompting, and agentic applications. However, classical ITL was developed in a symbolic setting. It assumes an organized knowledge space $S_0$ at the start, and treats transmutations as discrete entities rather than probabilistic kernels. Section~\ref{sec:ModernITL} discusses these limitations and proposes a probabilistic extension of ITL for foundation models. In this extension, transmutations are treated as stochastic operators over inferential knowledge states. A system selects transmutation programs under uncertainty. We formalize this selection process using a system-level information bottleneck principle inspired by the classical information bottleneck~\cite{tishby2000information}. Finally, sections~\ref{sec:alternative_views} and~\ref{sec:Conclusion} conclude the paper by considering alternative single-strategy inferential schemes. Sections~\ref{sec:Applications_ITL} and~\ref{sec:ModernITL} argue for the following position: \textbf{Inferential Theory of Learning should be extended and adopted as a theory of inference-time computation for deployed foundation models.}

\section{Classical ITL for Test-time Computations in Foundation Models}
\label{sec:Applications_ITL}

\paragraph{Notations.} We start by describing ITL based on foundation model notations. We assume the existence of a knowledge space $\mathcal{K}$. Next, we assume a well-trained foundation model $K_\theta$ with parameters $\theta$ that stores the parametric knowledge. This can be accessed at inference by some input $x$. Let $K_{\mathrm{ext}}$ denote non-parametric and persistent external knowledge, such as retrieval documents, databases, and tool availability. Let $K_{\mathrm{mem}}^t$ denote non-persistent or session-level memory at inference step $t$, including the task input $x$ and previous output $y_{t-1}$, system prompts, in-context demonstrations, and intermediate states among others. In ITL, the effective background knowledge\footnote{The original instantiation in~\cite{michalski1993inferential} did not differentiate between parametric and non-parametric knowledge. Our goal is to only consider test-time compute and hence, we make this differentiation explicit. Our definition of `classical ITL' is an adaptation of ITL to foundation model literature.} at step $t$ is
\begin{equation}\label{eq:K}
    B_t \;=\; K_\theta \cup K_{\mathrm{ext}} \cup K_{\mathrm{mem}}^t.
\end{equation}
Note that the input information $x$ is part of the background knowledge. Neither the parametric model nor the persistent memory\footnote{$K_{\mathrm{ext}}$ can be updated in agentic AI applications (Section~\ref{subsec:ITL_Agentic_AI}) or in multi-turn conversation settings. For simplicity, we ignore these cases.} are updated during the inference process and hence are not appended with the superscript $t$. If $u_t$ represents some confidence or uncertainty estimate, then the knowledge state at time $t$ is given by $S_t \;=\; \bigl(B_t, u_t\bigr)$. An ITL transmutation $\tau_j$ performs the following operation:
\begin{equation}
\tau_j : S_t \longrightarrow S_{t+1}.
\end{equation}
The choice $j$ of any transmutation is controlled by the end goal $G$. Note that we assume this is known, but in practice, it may be evolving over time steps and be represented as $G_t$.

\paragraph{Transmutations in ITL.} The transmutation functions instantiated in the classical ITL framework~\cite{michalski1993inferential} are presented in Table~\ref{tab:classical_itl_transmutations}. Michalski explicitly suggests that his transmutation set maybe extended based on utility. Additionally, these transmutations are not one-shot operators. In other words, multiple iterations of the same operator may act on $S_0$ before obtaining the final state $S_T$ ($T = 2$ in Fig.~\ref{fig:Concept}). 

\paragraph{Inference in ITL.} A complete inference-time computation is described as, 
\begin{equation}\label{eq:ITL_Transmute}
    S_0 \xrightarrow{\tau_0} S_1 \xrightarrow{\tau_1} \cdots
\xrightarrow{\tau_{T-1}} S_T,
\qquad
y_T = g(S_T),
\end{equation}
where $g(\cdot)$ is the task-head or decoder. In this paper, we term Eq.~\ref{eq:ITL_Transmute} as a transmutation program.

Across reasoning models, intelligent prompting, and agentic AI, we use Eq.~\ref{eq:ITL_Transmute} to showcase the utility of the ITL transmutation set. The three applications showcase complementary utility of ITL: (i) in reasoning, ITL formalizes operations that handle model outputs, (ii) in intelligent prompting, ITL formalizes operations that handle model inputs, and (iii) in agentic AI, ITL formalizes operations that handle external tools and capabilities.

\begin{table}[t]
\centering
\small
\begin{tabular}{p{3.0cm}p{1cm}p{8.7cm}}
\hline
\textbf{Transmutation} & \textbf{Symbol} & \textbf{Description} \\
\hline

Generalization /
& \(\tau_{\mathrm{gen}}\)
& Transforms specific instances into broader rules and hypotheses.\\
Specialization & \(\tau_{\mathrm{spec}}\)
& Restrict broader rules to solve a narrower task or goal. \\

\hline

Abstraction / Concretion
& \(\tau_{\mathrm{abs}}\)
& Removes details while preserving higher-level structure relevant to the goal; produces a compressed or more general representation. \\

& \(\tau_{\mathrm{conc}}\)
& Instantiates an abstract concept, rule, or schema into a concrete case, example, action, or solution. \\

\hline

Association / Disassociation
& \(\tau_{\mathrm{assoc}}\)
& Creates or strengthens links among facts, concepts, examples, hypotheses, or knowledge structures. \\

& \(\tau_{\mathrm{disassoc}}\)
& Removes, weakens, or rejects links among knowledge elements when they are irrelevant, misleading, inconsistent, or unsupported. \\

\hline

Similization / Dissimilization
& \(\tau_{\mathrm{sim}}\)
& Transforms or interprets one knowledge structure by making it similar to another; supports analogy, exemplar matching, and transfer. \\

& \(\tau_{\mathrm{dissim}}\)
& Emphasizes differences between superficially similar structures; supports contrast, exception handling, and avoiding false analogy. \\

\hline

Characterization / Discrimination
& \(\tau_{\mathrm{char}}\)
& Describes the salient properties, type, structure, or role of an object, task, state, hypothesis, or candidate solution. \\

& \(\tau_{\mathrm{disc}}\)
& Separates alternatives, distinguishes valid from invalid candidates, or selects among competing hypotheses or outputs. \\

\hline

Explanation / Prediction
& \(\tau_{\mathrm{expl}}\)
& Constructs premises, mechanisms, or intermediate knowledge that account for observed facts or candidate conclusions. \\

& \(\tau_{\mathrm{pred}}\)
& Derives expected consequences, answers, future states, or outcomes from current knowledge and background assumptions. \\

\hline

Derivation / Reformulation / Randomization
& \(\tau_{\mathrm{deriv}}\)
& Produces consequences from existing premises and background knowledge, usually by deductive or rule-governed inference. \\

& \(\tau_{\mathrm{reform}}\)
& Changes the representation of a problem, hypothesis, or knowledge structure without necessarily changing its semantic content. \\

& \(\tau_{\mathrm{rand}}\)
& Introduces variation, perturbation, or stochastic alternatives into the knowledge state or search process. \\

\hline

Insertion / Deletion
& \(\tau_{\mathrm{ins}}\)
& Adds new information, facts, examples, constraints, observations, or intermediate products to the knowledge state. \\

& \(\tau_{\mathrm{del}}\)
& Removes information from the knowledge state, especially if irrelevant, redundant, misleading, stale, or contradicted. \\

\hline

Replication / Destruction
& \(\tau_{\mathrm{rep}}\)
& Copies, preserves, or propagates a useful knowledge structure, branch, example, rule, or intermediate result. \\

& \(\tau_{\mathrm{destr}}\)
& Eliminates a knowledge structure, branch, hypothesis, plan, or candidate state that is invalid, low-value, or harmful. \\

\hline

Sorting / Unsorting
& \(\tau_{\mathrm{sort}}\)
& Orders knowledge objects, candidates, examples, branches, or hypotheses according to relevance, value, confidence, or priority. \\

& \(\tau_{\mathrm{unsort}}\)
& Removes, relaxes, perturbs, or randomizes an imposed ordering; supports exploration and diversity. \\

\hline
\end{tabular}
\caption{Classical ITL transmutations, following Michalski's transmutation families.}
\label{tab:classical_itl_transmutations}\vspace{-5mm}
\end{table}

\subsection{ITL in Reasoning Models}

\paragraph{Reasoning modes in literature.} The current landscape of inference-time compute is studied under the umbrella of large reasoning models. These models include OpenAI's o-series models~\cite{jaech2024openai}, Anthropic's Claude 3.7 Sonnet~ \cite{anthropic_claude37_2025}, and DeepSeek-R1~\cite{guo2025deepseekr1} among others. All these models are statistically pretrained foundation models whose post-training and inference-time procedures can generate long reasoning chains. Reasoning modes maybe divided into two modes: (i) fast reasoning mode where outputs are generated via induction, and (ii) slower reasoning modes where models reflect on decisions~\cite{prabhushankar2022introspective}. Slow reasoning modes are generally induced during training by utilizing a chain-of-thought (CoT)~\cite{wei2022cot} learning regime along with train-time reinforcement learning~\cite{openai_learning_to_reason_2024}. CoT prompting shows that eliciting intermediate reasoning steps can improve performance on multiple reasoning tasks~\cite{wei2022cot}. Additionally, models check for self-consistency by sampling diverse reasoning paths and aggregating the most consistent answers~\cite{wang2022selfconsistency}. Tree-of-Thoughts generalizes CoT into explicit search over intermediate thought states, including self-evaluation, lookahead, and backtracking~\cite{yao2023tot}. ReAct interleaves reasoning traces with actions, allowing the model to query external sources or environments during problem solving~\cite{yao2023react}. Some of these techniques require training data to be presented in ways that allow CoT reasoning. DeepSeek~\cite{guo2025deepseekr1} goes one step further and suggests that reasoning patterns such as self-reflection and verification emerge from reinforcement learning without human-labeled reasoning trajectories. ChatGPT is imbued with external tools that allows it to agentically call on these tools as required~\cite{openai_o3_o4mini_2025,openai_o3_o4mini_cookbook_2025}. Note that reasoning models, including from OpenAI and Claude among others allow users to choose the fast reasoning mode or longer reasoning mode based on token budgets at inference.

\paragraph{ITL in Reasoning.}
Reasoning models can be interpreted as inducing an implicit policy over classical ITL transmutations. Given the shared state notation \(S_t=(B_t,u_t)\), a trained reasoning model can be modeled as a mixture over admissible transmutation programs, without explicitly naming the transmutation \(\tau_j\):
\[
P_{\theta^\star}(S_{t+1}\mid S_t,K_\theta,G)
\approx
\sum_{\tau_j\in\mathcal T_{\mathrm{ITL}}}
\pi_{\theta^\star}(\tau_j\mid S_t,G)
P_{\tau_{j}}(S_{t+1}\mid S_t,K_\theta,G),
\]
where $\pi_{\theta^\star}(\tau_j\mid S_t,G)$ denotes the transmutation-selection policy induced by the trained model, i.e., the probability of selecting transmutation $\tau_j$ from the admissible set $\mathcal{T}_{\mathrm{ITL}}$ given the current knowledge state $S_t$ and goal $G$. In fast reasoning, the trajectory may be short, often only characterization and prediction,
\[
S_0
\xrightarrow{\tau_{\mathrm{char}}}
S_1
\xrightarrow{\tau_{\mathrm{pred}}}
S_2.
\]
In slower reasoning, the trajectory may include characterization, sorting, explanation, derivation, discrimination, and confirmation-like uses of characterization/discrimination:
\[
S_0
\xrightarrow{\tau_{\mathrm{char}}}
S_1
\xrightarrow{\tau_{\mathrm{sort}}}
S_2
\xrightarrow{\tau_{\mathrm{expl}}}
S_3
\xrightarrow{\tau_{\mathrm{deriv}}}
S_4
\xrightarrow{\tau_{\mathrm{disc}}}
\cdots
S_T.
\]
Thus, modern reasoning procedures like chain-of-thought, self-consistency, Tree-of-Thoughts, and ReAct-style reasoning are composed of classical transmutations such as explanation, derivation, randomization, replication, sorting, discrimination, and reformulation. Thinking-time or token-budgets in reasoning models can therefore be interpreted as human-controllable capacity on the feasible depth, branching, and uniqueness of the transmutation program. Additionally, we make no assumption regarding the reasoning capabilities of models themselves, and strictly treat reasoning as transmutations governed by user-defined constraints.

\subsection{ITL for Intelligent Prompting}
\label{subsec:ITL_Intelligent_Prompting}

\paragraph{Intelligent prompting in literature.} Intelligent prompting refers to adapting a foundation model for specific tasks at inference by changing the information and instructions supplied to it, rather than updating model parameters. This includes system prompts and task instructions, few-shot demonstrations and prompt context, decomposition prompts such as chain-of-thought and least-to-most prompting, active prompting, self-consistency, prompt refinement, and automatic prompt engineering. Prompt surveys organize the field around instruction design, in-context learning, thought generation, decomposition, ensembling, self-criticism, and agents~\cite{schulhoff2024prompt}. In-context and few-shot learning was popularized as a way for large language models to perform new tasks from demonstrations in context~\cite{brown2020fewshot}. Theoretically, in-context learning has since been analyzed through bayesian, statistical, gradient-descent, and algorithmic lenses~\cite{xie2022implicit_bayes,dong2024icl}. CoT prompting elicits intermediate reasoning traces~\cite{wei2022cot} while least-to-most prompting decomposes complex problems into simpler subproblems~\cite{zhou2022least_to_most}. Similarly, active prompting selects informative examples by uncertainty before inserting them into a CoT prompt~\cite{diao2024active_prompting, chowdhury2026bald}. Automatic prompt engineering treats prompt construction as an optimization problem over discrete, continuous, or hybrid prompt spaces: APE searches candidate instructions~\cite{zhou2022ape}, ProTeGi uses textual gradients and beam search~\cite{pryzant2023protegi}, OPRO uses LLMs as optimizers~\cite{yang2023opro}, PromptBreeder evolves prompts~\cite{fernando2023promptbreeder}, and MIPRO optimizes instructions and demonstrations for multi-stage language-model programs~\cite{opsahlong2024mipro}. Thus, intelligent prompting is a family of inference-time procedures for choosing, editing, decomposing, verifying, and optimizing the context seen by a frozen model.

\paragraph{ITL in Intelligent Prompting.}
Intelligent prompting externalizes part of the transmutation control into the construction of \(C_t\), the working context and control state. A system prompt $p_{\mathrm{sys}}$ or task instruction $p_{\mathrm{inst}}$ primarily specializes generalized parametric knowledge toward the goal,
\[
\tau_{\mathrm{spec}}: C_t \mapsto C_t\cup\{p_{\mathrm{sys}},p_{\mathrm{inst}}\}.
\]
Few-shot demonstrations instantiate insertion, association, similization, and specialization and the transmutation are given by
\[
\tau_{\mathrm{ins}}
\rightarrow
\tau_{\mathrm{assoc}}
\rightarrow
\tau_{\mathrm{sim}}
\rightarrow
\tau_{\mathrm{spec}}.
\]
Chain-of-thought rationales combine explanation and derivation, \(\tau_{\mathrm{expl}}\rightarrow\tau_{\mathrm{deriv}}\). Self-consistency can be represented as randomization, replication, sorting, and discrimination over plausible reasoning paths:
\[
\tau_{\mathrm{rand}}
\rightarrow
\tau_{\mathrm{rep}}
\rightarrow
\tau_{\mathrm{sort}}
\rightarrow
\tau_{\mathrm{disc}}.
\]
Prompt optimization methods similarly search over specializations, insertions, deletions, and sorted/discriminated candidate prompts. Using ITL, researchers can identify the semantic type of the context transformation that is being applied for existing techniques, and can also propose new techniques that emerge from existing transmutations. Note that during inference, prompt-based adaptation is the same as reasoning-model transmutation programs during training.

\subsection{ITL for Agentic AI}
\label{subsec:ITL_Agentic_AI}

\paragraph{Agentic AI in literature.} Agentic foundation-model systems extend prompting by letting the model retrieve evidence, select exemplars, invoke tools, call functions, write and read memory, interact with environments, and search over intermediate states. Retrieval-augmented generation~\cite{lewis2020rag} combines parametric model knowledge with non-parametric memory for knowledge-intensive generation. Similarly, in-context retrieval-augmented language models~\cite{ram2023ralm} prepend retrieved documents to the input context without changing model weights. Retrieved-demonstration ICL treats exemplar selection itself as an adaptive retrieval problem~\cite{luo2024context}. Tool-augmented systems extend language models with external procedures: (i) Toolformer learns to call APIs~\cite{schick2023toolformer}, (ii) PAL and Program-of-Thoughts delegate parts of reasoning to executable programs~\cite{gao2023pal,chen2022program}, and (iii) ReAct interleaves reasoning traces with external actions and observations~\cite{yao2023react}. Memory-bearing and self-reflective agents such as Reflexion~\cite{shinn2023reflexion} store verbal feedback for future trials, and memory surveys identify persistent memory as key for long-horizon LLM agents~\cite{zhang2025survey}. Search-based agents such as Tree-of-Thoughts and Language Agent Tree Search maintain branches, scores, and backtracking over thought and action states~\cite{yao2023tot,zhou2023lats}. Context-engineering surveys unify all these components as parts of a shared inference-time design space~\cite{mei2025survey}.

\paragraph{ITL in Agentic AI.}
Agentic AI differs from intelligent prompting because the system can change not only the visible context \(C_t\), but also the persistent knowledge $K_{ext}$ in Eq.~\ref{eq:K}. This is performed through external evidence, tool outputs, environment observations, and memory. However, the parametric knowledge remains unchanged. Operations in Agentic AI can be treated as programs over classical ITL transmutations. Using only transmutation notations, retrieval and exemplar selection, can be represented as reformulation, association, sorting, insertion, and abstraction:
\[
\tau_{\mathrm{reform}}
\rightarrow
\tau_{\mathrm{assoc}}
\rightarrow
\tau_{\mathrm{sort}}
\rightarrow
\tau_{\mathrm{ins}}
\rightarrow
\tau_{\mathrm{abs}}.
\]
Tool invocation and function calling can be instantiated as:
\[
\tau_{\mathrm{char}}
\rightarrow
\tau_{\mathrm{reform}}
\rightarrow
\tau_{\mathrm{deriv}}
\rightarrow
\tau_{\mathrm{ins}}.
\]
Memory write can be modeled as abstraction, replication, and insertion, while memory read corresponds to association, sorting, discrimination, and insertion. Search-based agents instantiate replication, randomization, sorting, destruction, and discrimination over branches. Thus, techniques in agentic AI can be described as step-wise transmutations: the system reformulates goals into actions, acquires new information, inserts it into some state $S_t$, and then re-characterizes the updated state before continuing.


\section{Probabilistic Extension to ITL}
\label{sec:ModernITL}
\paragraph{Limitations of Classical ITL.} Classical ITL formalizes learning as a goal-directed search using predefined transmutations over a knowledge space. Unlike SLT, it does not provide a risk minimization framework that guarantees convergence, given some task. We posit that classical ITL is incompatible for computing features within parametric machine learning algorithms for the following reasons. First, similar to expert systems~\cite{jackson1985introduction}, ITL presents human-interpretable rules for admissible transmutations. This severely limits the \emph{learning} capabilities of a parametric model that is randomly initialized at epoch zero. Second, classical ITL presupposes the existence of an organized knowledge space over which transmutations can act. However, the available knowledge space may not be appropriate for the given task. Third, classical ITL treats transmutations as discrete symbolic operations rather than stochastic transition kernels. It can say that a system must apply abstraction, reformulation, explanation, or discrimination, but it does not specify a probability distribution over operator choice $P(\tau_j\mid S_t,K_\theta,G)$, nor a transition model over resulting states, $P_{\tau_j}(S_{t+1}\mid S_t,K_\theta,G)$. This makes classical ITL under-specified as a predictive theory of foundation-model inference. Fourth, classical ITL does not provide a quantitative account of goal satisfaction or uncertainty propagation. Although it recognizes that knowledge can change in content, organization, and certainty, it does not define a modern probabilistic goal functional such as
\[
P(G=1\mid S_t),
\qquad
g(S_t),
\qquad
\text{or}
\qquad
\Delta_G(S_t,S_{t+1}).
\]
Without such quantities, it is difficult to compare transmutation programs, or allocate inference-time compute.

\paragraph{Probabilistic ITL.} In this paper, we argue for the adoption of a probabilistic interpretation of ITL. A probabilistic ITL can retain the classical transmutation vocabulary while adding distributions over operator choice, stochastic transition kernels over knowledge states, probabilistic goal satisfaction, uncertainty propagation, and cost-sensitive trajectory selection:
\begin{equation}\label{eq:Prob_goal}
    \Pi^\star
\in
\arg\max_{\Pi=(\tau_0,\ldots,\tau_{T-1})}
\mathbb{E}\!\left[P(G=1\mid S_T)\right]
-
\lambda \operatorname{Cost}(\Pi).
\end{equation}

This probabilistic extension connects the computation aspects of foundation-model reasoning, intelligent prompting, and agentic test-time compute to ITL.

\subsection{System-Level Information Bottleneck Principle}
\label{subsec:system_level_ib}

We operationalize the probabilistic ITL in Eq.~\ref{eq:Prob_goal} through the classical information bottleneck principle (IBP). IBP seeks a compressed representation \(Z\) of an input \(X\) that preserves information about a relevance variable \(Y\)~\cite{tishby2000information}. It is commonly written as 
\begin{equation}
\min_{p(z\mid x)} I(X;Z)-\beta I(Z;Y),
\end{equation}
where \(I(\cdot;\cdot)\) denotes mutual information and the lagrangian \(\beta>0\) controls the relevance-compression tradeoff. IBP operates in the architecture level to obtain a compressed representation that performs the task. Analogously, Eq.~\ref{eq:Prob_goal} ensures that the transmutation program only utilizes the necessary transmutations that are required to solve a task. In literature, IBP is extended to understand training dynamics~\cite{schneider2024understanding}, self-supervised learning~\cite{kokilepersaud2025adadim}, as well as theoretical machine learning~\cite{goldfeld2020information}. However, a unified information-theoretic account of IBP that jointly models parametric knowledge, context, retrieval, tools, outputs, external memory, and transmutation-level control is lacking.

\begin{table}[t!]
\centering
\small
\begin{tabularx}{\linewidth}{@{}p{4.0cm}X@{}}
\toprule
\textbf{Operation or classical transmutation} & \textbf{Information-theoretic role under probabilistic ITL} \\
\midrule

Retrieval / evidence insertion &
A modern operation realized by \(\tau_{\mathrm{reform}}\rightarrow\tau_{\mathrm{assoc}}\rightarrow\tau_{\mathrm{sort}}\rightarrow\tau_{\mathrm{ins}}\). It introduces side information \(E_t^{\mathrm{retr}}\in Z_t\), with incremental value measured by
\(I(\Omega_G;E_t^{\mathrm{retr}}\mid S_t,K_\theta,G)\). \\

Tool use / function calling &
A modern operation realized by \(\tau_{\mathrm{char}}\rightarrow\tau_{\mathrm{reform}}\rightarrow\tau_{\mathrm{deriv}}\rightarrow\tau_{\mathrm{ins}}\). It introduces active side information \(O_t^{\mathrm{tool}}\in Z_t\), with incremental value measured by
\(I(\Omega_G;O_t^{\mathrm{tool}}\mid S_t,K_\theta,G)\). \\

Memory read &
A modern operation realized by \(\tau_{\mathrm{assoc}}\rightarrow\tau_{\mathrm{sort}}\rightarrow\tau_{\mathrm{disc}}\rightarrow\tau_{\mathrm{ins}}\). It reintroduces stored information from the mutable belief/background state \(B_t\), with value measured by
\(I(\Omega_G;E_t^{\mathrm{mem}}\mid S_t,K_\theta,G)\). \\

Memory write &
A modern operation realized by \(\tau_{\mathrm{abs}}\rightarrow\tau_{\mathrm{rep}}\rightarrow\tau_{\mathrm{ins}}\). If the write is a function of \(S_t\) and \(Z_t\), it does not create new information about \(\Omega_G\); it retains, compresses, indexes, or reorganizes information for future use. Its future value is measured by its effect on later \(I(\Omega_G;S_{t'}\mid K_\theta,G)\). \\

Abstraction \(\tau_{\mathrm{abs}}\) &
Compresses the current state \(S_t\) into a lower-burden representation while attempting to preserve goal-relevant information. Ideally, it reduces \(I(S_T;\mathcal X_T\mid K_\theta,G)\) while preserving \(I(S_T;\Omega_G\mid K_\theta,G)\). \\

Reformulation \(\tau_{\mathrm{reform}}\) &
Changes the representation, query, prompt, or subproblem form. By itself, it usually does not add side information, but it can increase downstream information gain by improving future \(I(\Omega_G;Z_t\mid S_t,K_\theta,G)\), especially for retrieval or tool use. \\

Derivation \(\tau_{\mathrm{deriv}}\) &
Propagates information already available in \(S_t\) and \(K_\theta\). Under the system-level DPI, derivation alone cannot increase information about \(\Omega_G\) beyond what is already in the current state, but it can make that information more explicit or usable. \\

Characterization / discrimination \(\tau_{\mathrm{char}},\tau_{\mathrm{disc}}\) &
Updates epistemic status by identifying task type, constraints, candidate validity, or distinctions among alternatives. If based only on \(S_t\), this reorganizes existing information; if coupled to an external verifier \(V_t^{\mathrm{ver}}\in Z_t\), it can add \(I(\Omega_G;V_t^{\mathrm{ver}}\mid S_t,K_\theta,G)\). \\

Sorting / unsorting \(\tau_{\mathrm{sort}},\tau_{\mathrm{unsort}}\) &
Allocates attention, context, or search priority across candidates, documents, branches, or memories. Sorting compresses decision-relevant alternatives by ranking them; unsorting relaxes the ranking to preserve exploration. These operators mainly affect the cost and trajectory terms \(C_\Pi\), not side information directly. \\

Deletion \(\tau_{\mathrm{del}}\) &
Removes irrelevant, redundant, stale, or misleading information from \(S_t\). It improves compression by reducing retained transcript information \(I(S_T;\mathcal X_T\mid K_\theta,G)\), but may harm performance if it removes information relevant to \(\Omega_G\). \\

Replication / destruction \(\tau_{\mathrm{rep}},\tau_{\mathrm{destr}}\) &
Replication preserves or branches candidate states; destruction prunes low-value states. Together they control the search frontier and affect the program cost \(C_\Pi\). They do not add side information unless paired with retrieval, tools, or verifier outputs. \\

Search / branching &
A modern control pattern realized by repeated \(\tau_{\mathrm{rep}}\), \(\tau_{\mathrm{rand}}\), \(\tau_{\mathrm{sort}}\), \(\tau_{\mathrm{destr}}\), and \(\tau_{\mathrm{disc}}\). It allocates compute across possible trajectories \(S_0\to\cdots\to S_T\), trading off expected goal information \(I(S_T;\Omega_G\mid K_\theta,G)\) against program cost \(C_\Pi\). \\

\bottomrule
\end{tabularx}
\caption{Information-theoretic roles of modern operations and classical ITL transmutations under probabilistic ITL. Modern operations such as retrieval, tool use, memory access, and search are treated as programs over classical ITL transmutations rather than as primitive ITL operators.}
\label{tab:itl_information_roles}
\end{table}

\paragraph{System variables.}
Let \(\Omega_G\) denote the goal-relevant latent variable for a given task. Depending on the application, \(\Omega_G\) may be the classification label, the relevant answer, the hidden environment state, the correct proof state, the desired program behavior, or the goal-satisfying plan. Let \(Z_t=(E_t^{\mathrm{retr}},O_t^{\mathrm{tool}},V_t^{\mathrm{ver}},O_t^{\mathrm{env}},H_t^{\mathrm{human}})\) denote new side information acquired at step \(t\), including retrieved evidence, tool observations, verifier outputs, environment feedback, or human feedback respectively. The system state evolves as \(S_{t+1}\sim P_{\tau_t}(\cdot\mid S_t,Z_t,K_\theta,G)\). When no external side information is acquired, \(Z_t=\varnothing\), and the step is just an internal transmutation over the existing state.

\paragraph{System-level DPI.}
Assume the update satisfies the Markov condition \(\Omega_G\to(S_t,Z_t,K_\theta,G)\to S_{t+1}\). Since \(K_\theta\) and \(G\) are fixed for the task, applying the data processing inequality (DPI) conditionally gives \(I(\Omega_G;S_{t+1}\mid K_\theta,G)\leq I(\Omega_G;S_t,Z_t\mid K_\theta,G)\). By the chain rule, \(I(\Omega_G;S_t,Z_t\mid K_\theta,G)=I(\Omega_G;S_t\mid K_\theta,G)+I(\Omega_G;Z_t\mid S_t,K_\theta,G)\). Hence,
\begin{equation}
I(\Omega_G;S_{t+1}\mid K_\theta,G)
-
I(\Omega_G;S_t\mid K_\theta,G)
\leq
I(\Omega_G;Z_t\mid S_t,K_\theta,G).
\label{eq:system_dpi_step}
\end{equation}
Iterating over \(T\) steps yields
\begin{equation}
I(\Omega_G;S_T\mid K_\theta,G)
\leq
I(\Omega_G;S_0\mid K_\theta,G)
+
\sum_{t=0}^{T-1}
I(\Omega_G;Z_t\mid S_t,K_\theta,G).
\label{eq:system_dpi}
\end{equation}
Equation~\eqref{eq:system_dpi} states that the system's information about the goal-relevant latent variable can increase only through side information acquired during inference. Internal transmutations may reorganize, compress, expose, or select information already present in \(S_t\), but they do not create new information about \(\Omega_G\) unless new evidence enters through \(Z_t\).

\paragraph{Full trajectory and compression.}
For agentic foundation models, the bottleneck should be defined over the full inference trajectory, instead of within the architecture. Let \(\mathcal X_T=(S_{0:T},\tau_{0:T-1},Z_{0:T-1},H_\theta^{0:T},Q_{0:T},A_{0:T},O_{0:T},F_{0:T},\Gamma_{0:T})\) denote the full system transcript, including states, transmutation choices, side information, activations, queries, actions, observations, search frontiers, and epistemic-status variables. The final state \(S_T\) acts as the compressed task-facing representation produced by the inference process. A system-level information bottleneck objective is
\begin{equation}
\mathcal L_{\mathrm{SysIB}}
=
I(S_T;\mathcal X_T\mid K_\theta,G)
-
\beta I(S_T;\Omega_G\mid K_\theta,G)
+
\lambda_Z C_Z
+
\lambda_\Pi C_\Pi.
\label{eq:system_ib}
\end{equation}
The first term penalizes retaining irrelevant transmutation information in the final state. The second term rewards preserving goal-relevant information. The term \(C_Z=\sum_{t=0}^{T-1}c_Z(Z_t)\) penalizes external information acquisition, such as retrieval, tool use, verifier calls, and environment interactions, while \(C_\Pi=\sum_{t=0}^{T-1}c_\tau(\tau_t)\) penalizes transmutation-program cost (either the number of transmutations used or the length of unique transmutations utilized).

Equivalently, one can write the maximization form
\begin{equation}
\Pi^\star
\in
\arg\max_{\Pi}
\left[
I(S_T;\Omega_G\mid K_\theta,G)
-
\lambda_0 I(S_T;\mathcal X_T\mid K_\theta,G)
-
\sum_{t=0}^{T-1}
\lambda_t\,\mathbb E[c_\tau(\tau_t)]
-
\sum_{t=0}^{T-1}
\mu_t\,\mathbb E[c_Z(Z_t)]
\right].
\label{eq:system_ib_max}
\end{equation}
This objective says that an agent should not merely maximize context length, retrieval count, search width, tool calls, or reasoning tokens. Instead, it should maximize the amount of goal-relevant information retained in the final state per unit of inference-time cost.

\paragraph{ITL interpretation.}
We recast the classical transmutation operations from Table~\ref{tab:classical_itl_transmutations} into their information-theoretic definitions and present them in Table~\ref{tab:itl_information_roles}. The system-level bottleneck gives an information-theoretic interpretation of classical ITL transmutations. Insertion increases state information by adding \(Z_t\) to \(S_t\); abstraction compresses \(S_t\) while attempting to preserve information about \(\Omega_G\); reformulation changes representation without changing information content; derivation propagates information already present in the state; discrimination and characterization update uncertainty and select among alternatives; deletion removes nuisance or misleading information; and sorting allocates attention or search priority. Thus, probabilistic ITL in conjunction with system-level information bottleneck principle quantifies new knowledge that is acquired during the inference process. 


\section{Alternative Views}
\label{sec:alternative_views}

\paragraph{Inductive inference is sufficient in deployed models.}
The inductive view treats inference as statistical prediction on learned patterns. The maximum likelihood estimate (MLE) is an instance of inductive inference. MLE assigns high probability to observed sequences and then generalizes to new inputs. The MLE view is supported by numerous advances in SLT where the train and test data are independently drawn from identical distributions~\cite{vapnik1998statistical,bishop2006pattern}. It also provides weak guarantees for fast inference modes in which the model maps a prompt to an output primarily by pattern completion. However, inductive inference is a best guess approach. The truth of the outputs cannot be ascertained~\cite{zhang2025position} and the model interpretability may not be faithful~\cite{jacovi2020towards}. Additionally, it treats external non-parametric memory as additional conditioning variables rather than multifarious knowledge operations. Thus, while induction maybe sufficient for fast thinking modes, it is unreliable for more complex tasks.
\vspace{-2mm}
\paragraph{Deductive inference is sufficient in deployed models.}
The deductive view treats inference as symbol manipulation according to explicit rules. In deductive systems, knowledge is represented as rules, facts, or formulae, and inference proceeds by applying predefined transformations that preserve truth or satisfy a specification~\cite{jackson1985introduction}. Deductive systems are desirable in safety-critical applications since they provide validity conditions, transparent rule application, and, in formal settings, truth and completeness guarantees~\cite{zhang2025position}. Hence, deduction is essential for applications including theorem proving, program verification, type checking, and constraint satisfaction. However, deduction alone is insufficient for foundation-model inference. Most user tasks are underspecified, noisy, ambiguous, context-dependent, or open-world. The system must often decide the relevance of information, retrieve missing information, generate candidate explanations, and revise representations all of which cannot be hard-coded into the system. Classical expert systems also face brittleness and knowledge-acquisition bottlenecks when their rule bases failed to cover novel situations~\cite{jackson1985introduction}. Hence, deduction is sufficient in niche applications but not for general-purpose foundation models.
\vspace{-2mm}
\paragraph{Abductive inference is sufficient in deployed models.}
Both in AI and philosophy, abduction is often formalized as inference to the best explanation (IBE)~\cite{harman1965inference,lipton2004inference} where \emph{best explanation} is generally the least complex explanation. Abduction is relevant in foundation models since tasks require explanation, hypothesis generation, commonsense, and scientific reasoning. However, abduction cannot account for some operators in Table~\ref{tab:classical_itl_transmutations} including derivation, retrieval, and discrimination. Moreover, the least complex explanation may not be correct, especially when the evidence is incomplete. Additionally, abductive reasoning is common-sense based reasoning rather than mathematical reasoning. As such, its utility is in specific real world scenarios - police investigations~\cite{carson2009abduction}, medical diagnostics~\cite{magnani1992abductive}, automobile diagnostics~\cite{finin1989abductive}, archaeology~\cite{thagard1997abductive}, ontology~\cite{elsenbroich2006case}, and psychology~\cite{shank1998extraordinary} among others. In all these cases, the formulation of abduction is based on first-order logic. Modern deep learning algorithms have far exceeded the capabilities of first-order logic. Only recently, computational abductive reasoning has shown some success for robustness in deep neural networks~\cite{prabhushankar2022introspective}. As such, abduction is an essential inferential scheme, but cannot be the only strategy.
\vspace{-2mm}
\paragraph{Initial Knowledge State is insufficient to allow ITL.} A fundamental assumption of ITL is that the initial knowledge state $S_0$ is sufficiently meaningful to allow transmutations. However, theoretical bounds on high-dimensional data geometry demonstrate that neural representations are vulnerable to imperceptible adversarial perturbations~\cite{shafahi2018adversarial}. Additionally, transformer-based language models systematically suffer from representation degeneration and severe anisotropy [2], where word and context embeddings collapse into a narrow, high-density cone in vector space. In such cases, transmutations $\tau_j$ operate over ungrounded knowledge features. Transmutations may amplify latent representation noise, producing spurious knowledge states and invalid trajectories. Consequently, a skeptical alternative view holds that representations learned solely via standard next-token prediction are fundamentally insufficient to justify formal theoretical claims at test time. Alternative formalisms at training, including iterative amortized inference~\cite{mittal2025iterative} must be employed. However, the empirical success and widespread deployment of foundation models are yielding rich volumes of multi-turn interaction data. For instance~\cite{bauerle2026intentmaking} studies weeks worth of interactions between AlphaEvolve and mathematicians. These real-world interactions, spanning human feedback, tool usage, and iterative problem-solving, provide the necessary data to formalize ITL in practice. Systematically studying the test-time inference pipeline through frameworks like ITL may offer crucial inductive biases for post-training, ultimately helping produce more structured and semantically stable initial knowledge spaces.

\paragraph{Test-time computations are repeated context updates and conditioning.} Test-time computation can alternatively be viewed as repeated retrieval and memory conditioning, where each context updates the subsequent predictive distribution and solution space. For instance,~\cite{xie2022implicit_bayes} describe in-context learning as implicit bayesian inference, in which examples in the context reshape the posterior over a latent task and consequently, the predictive distribution. Note that ITL supports this view. The system-level data processing inequality in Eq.~\ref{eq:system_dpi} conditions the upper bound of the mutual information gain on the previous system state $S_t$. $S_t$ includes the system prompts, previous outputs, and in-context demonstrations as part of the session level memory $K_{mem}^t$ from Eq.~\ref{eq:K}. In addition, ITL characterizes the state transformation that each conditioning step performs. This distinction makes otherwise homogeneous context updates identifiable as different transmutations, enabling transmutation-specific analysis of reasoning trajectories, information gain, cost, and eventually policy selection over which transmutation should be performed next. 

\section{Conclusion}
\label{sec:Conclusion}
In this paper, we make three claims. First, deployed foundation models must be analyzed as multi-strategy inference systems rather than only inductive predictors. Second, classical ITL provides the required taxonomy for describing modern test-time computation techniques across reasoning, prompting, and agentic AI. Third, a probabilistic and information-theoretic extension of ITL can turn this taxonomy into a goal-directed function of uncertainty and cost. Our position is therefore that \textbf{Inferential Theory of Learning should be extended and adopted as a theory of inference-time computation for deployed foundation models.} 

Beyond providing a descriptive vocabulary, operationalizing ITL could enable several practical capabilities. Transmutation-program composition and depth could provide a structural measure of reasoning complexity beyond final-task accuracy. Separating parametric from inference-time information could support information-source attribution for diagnosing model errors. Explicit transmutation costs could enable user-controlled inference budgets by restricting the number and cost of permitted operations. Finally, comparing expected information gain against acquisition cost could support adaptive information acquisition, allowing systems that can decide (i) when to reason internally, (ii) when to retrieve, (iii) when to call tools, (iv) when to verify, and (v) when to stop. Together, these directions would move foundation-model inference from ad-hoc test-time heuristic computations toward principled, and resource-aware computations.

Future work should make this framework operational. Our formulation of ITL is primarily conceptual, and operationalizing it introduces important computational and data requirements. A direct implementation of Eq.~\ref{eq:system_ib_max} may require estimating the expected information gain of candidate transmutations online via Monte Carlo sampling. However, a brute-force realization through Monte Carlo sampling over candidate state transitions could be prohibitively expensive for large foundation models, motivating learned or approximate estimators. Learning the corresponding transmutation policy also requires interaction trajectories linking inference-time actions to information gain, goal satisfaction, and resource allocation. This data is currently not available at the scale of conventional pretraining corpora. Furthermore, the costs of internal computation, retrieval, tool use, and verification are application dependent and may themselves need to be learned or calibrated. However, as foundation models are increasingly adopted and generate richer interaction trajectories, these data will enable ITL to progress from a descriptive framework toward learned, resource-aware policies for inference-time computation.

\begin{ack}
The work is supported by the Franklin Foundation through the John and Marilu McCarty Chair Professorship and by the ML4Seismic Consortium at Georgia Tech.
\end{ack}

\bibliographystyle{IEEEbib}
\bibliography{references}

\appendix
\newpage
\section{Appendix}
\label{sec:Appendix}

\subsection{Knowledge Space}

Michalski~\cite{michalski1993inferential} characterizes a knowledge space in terms of content, organization, and certainty. We retain this characterization in our adaptation of ITL, but interpret these components in the context of modern foundation models. In particular, we use \emph{certainty} as an umbrella notion whose operationalization may include confidence, uncertainty, provenance, or warrant depending on the knowledge source and application. Table~\ref{tab:knowledge-space-components} summarizes these three dimensions for the components of the effective background knowledge defined in Eq.~\ref{eq:K}. Of these components, note that only $K_{\theta}$ is learned parametrically. $K_{\mathrm{ext}}$ and $K_{\mathrm{mem}}^{t}$ provide non-parametric knowledge available at inference time.

\begin{table*}[t] 
\centering 
\small 
\setlength{\tabcolsep}{5pt} 
\renewcommand{\arraystretch}{1.15} 
\begin{tabularx}{\textwidth}{ >{\raggedright\arraybackslash}p{0.10\textwidth} >{\raggedright\arraybackslash}X >{\raggedright\arraybackslash}X >{\raggedright\arraybackslash}p{0.40\textwidth}} 
\toprule 
\textbf{Knowledge} & \textbf{Content} & \textbf{Organization} & \textbf{Certainty} \\ \midrule 
$K_{\theta}$ & Learned knowledge evaluated via benchmarks & Representation geometry (e.g., clustering, effective rank) & Softmax probabilities and other uncertainty metrics \\ 
\addlinespace[2pt] $K_{\mathrm{ext}}$ & Domain-specific facts, rules, and constraints & Knowledge graphs or constraint bounds & Application-dependent quantitative measures (e.g., retrieval relevance scores and source provenance) \\ 
\addlinespace[2pt] $K_{\mathrm{mem}}^{t}$ & User prompts and context & Unstructured & Bayesian metrics (e.g., ICL task alignment) \\ 
\bottomrule 
\end{tabularx} 
\caption{Interpretation of the three components of the effective background knowledge in Eq.~\ref{eq:K} through Michalski's characterization of a knowledge space in terms of content, organization, and certainty. In modern foundation models, certainty may encompass confidence, uncertainty, provenance, or warrant depending on the application.} 
\label{tab:knowledge-space-components} 
\end{table*}

\subsection{System-Level Information Bottleneck under Goal-drift}

The system-level information bottleneck in Eq.~\ref{eq:system_ib} defines compression between the complete inference transcript $\mathcal{X}_T$ and the final state $S_T$. This formulation evaluates the inference procedure globally: $S_T$ should preserve information that is relevant to the goal while discarding unnecessary information accumulated along the trajectory. An alternative formulation is to impose a sequence of local information bottlenecks at individual inference steps. Such a formulation is particularly useful when the system decomposes a global goal $G$ into a sequence of intermediate sub-goals \[ G_{0:T} = (G_0,G_1,\ldots,G_T). \] Rather than requiring compression only at the terminal state, each transition $S_t\rightarrow S_{t+1}$ can then be encouraged to retain information relevant to the next sub-goal while limiting unnecessary dependence on the information processed at that step. Let $\mathcal{X}_t$ denote the information available to the system at step $t$, including the current state, acquired side information, and the variables required to execute the selected transmutation. A sequential extension of Eq.~\ref{eq:system_ib} can be written as 

\begin{align}\label{eq:sequential_sysib}  
\mathcal{L}_{\mathrm{Seq\text{-}SysIB}} =& \sum_{t=0}^{T-1} \Big[ I(S_{t+1};\mathcal{X}_t \mid K_\theta,G_{0:t}) - \beta I(S_{t+1};\Omega_{G_{t+1}} \mid K_\theta,G_{0:t+1}) \nonumber\\ &\qquad\qquad + \lambda_Z c_Z(Z_t) + \lambda_{\Pi} c_{\tau}(\tau_t) \Big] + \mu\sum_{t=0}^{T-1} D_{\mathrm{drift}} \!\left( G_t,G_{t+1}\mid S_t \right).
\end{align} 

The first two terms constitute a local information bottleneck. The compression term $I(S_{t+1};\mathcal{X}_t\mid K_\theta,G_{0:t})$ penalizes preserving information from the current computation that is unnecessary for constructing the next state. Conversely, $I(S_{t+1};\Omega_{G_{t+1}}\mid K_\theta,G_{0:t+1})$ rewards the next state for retaining information relevant to the current sub-goal. The two cost terms maintain the distinction introduced in Eq.~\ref{eq:system_ib}: $c_Z(Z_t)$ penalizes acquisition of external side information, such as retrieval, tool calls, verifier outputs, or environment observations, whereas $c_{\tau}(\tau_t)$ penalizes execution of the transmutation program itself. Importantly, Eq.~\eqref{eq:sequential_sysib} should be interpreted as a sequential extension, or local surrogate, of the global objective in Eq.~\ref{eq:system_ib}, rather than as an unconditional algebraic identity. A decomposition of the global mutual-information terms into these per-step quantities requires additional assumptions about the trajectory factorization and the conditional dependencies among states and additional observations. Nevertheless, under the Markov structure assumed for the state transition, \[ S_{t+1} \sim P_{\tau_t} (\cdot\mid S_t,Z_t,K_\theta,G_t), \] the sequential objective provides the necessary means to assign an information-compression objective to each transmutation. 

\paragraph{Sub-goal drift.} A step-wise objective adds an additional challenge that does not appear explicitly in the terminal formulation in Eq.~\ref{eq:system_ib}: the intermediate goal may itself change during inference. This is seen in real-world case studies, where the authors in~\cite{bauerle2026intentmaking} show that mathematical discovery goes through periods of intentmaking where users repeatedly discover, define, and refine their experimental goals while interpreting intermediate computational results. If $G_{t+1}$ is selected solely to maximize the utility of the next state, successive local objectives may induce large changes in the goal trajectory even when each individual transition is locally informative. We therefore introduce the regularizer \[ D_{\mathrm{drift}} (G_t,G_{t+1}\mid S_t), \] where $D_{\mathrm{drift}}$ is an application-dependent measure of the change between consecutive sub-goals. The coefficient $\mu\geq 0$ controls the allowable degree of sub-goal adaptation. When $\mu$ is large, the inference process favors stable sub-goal trajectories; when $\mu$ is small, the system is free to revise its intermediate objective as new evidence becomes available. This prevents arbitrary or catastrophic sub-goal shifts without requiring the goal sequence to remain fixed. Such goal evolution is relevant for interactive and agentic inference, where the system may refine its interpretation of a task after retrieval, tool observations, verifier feedback, or interaction with a user. Note that a change in $S_t$ represents a change in the system's knowledge state, whereas a change from $G_t$ to $G_{t+1}$ represents a change in what that knowledge state is being optimized to accomplish. The drift regularizer couples these two processes while still permitting goal refinement when new information warrants it. 

\paragraph{Relationship to the terminal objective.} The global and sequential formulations therefore provide complementary views of the same inference process. Eq.~\ref{eq:system_ib} evaluates the quality of the final compressed state $S_T$ with respect to the full transcript $\mathcal{X}_T$ and the global goal. In contrast, Eq.~\eqref{eq:sequential_sysib} evaluates the information efficiency of each state transition. When the goal remains fixed, $G_t=G$ for all $t$, the drift penalty vanishes and the formulation reduces to a sequence of local bottlenecks directed toward the same goal. When the goal evolves, the additional regularization makes explicit the trade-off between acquiring information, performing transmutations, adapting the current objective, and maintaining coherence across the overall inference trajectory. This sequential interpretation also provides a practical route toward learning transmutation policies. Rather than assigning credit only from the final state $S_T$, each transition may be evaluated according to the goal-relevant information retained in $S_{t+1}$ relative to its information-acquisition and computation costs. The system-level information bottleneck can therefore operate at two complementary scales: globally over the complete inference transcript and locally over the individual transmutations that construct the transcript.

\subsection{Summary of Notation} 
\label{app:notation} 
Table~\ref{tab:notation} summarizes the notation used throughout the paper. For a sequence $V_0,\ldots,V_T$, we use $V_{0:T}=(V_0,\ldots,V_T)$. 

\begingroup \small \setlength{\tabcolsep}{5pt} \renewcommand{\arraystretch}{1.15} \begin{longtable}{ >{\raggedright\arraybackslash}p{0.18\textwidth} >{\raggedright\arraybackslash}p{0.18\textwidth} >{\raggedright\arraybackslash}p{0.57\textwidth}} \caption{Summary of notation used in the paper.} \label{tab:notation}\\ \toprule \textbf{Notation} & \textbf{Category} & \textbf{Description} \\ \midrule \endfirsthead \multicolumn{3}{c}{ \tablename\ \thetable\ continued from the previous page }\\ \toprule \textbf{Notation} & \textbf{Category} & \textbf{Description} \\ \midrule \endhead \midrule \multicolumn{3}{r}{Continued on the next page}\\ \endfoot \bottomrule \endlastfoot 
\multicolumn{3}{l}{ \textbf{Knowledge and background variables} }\\ \addlinespace[2pt] $\mathcal{K}$ & Knowledge space & The space containing the knowledge available to, or representable by, the inference system. \\ $K_{\theta}$ & Parametric knowledge & Knowledge encoded in the parameters $\theta$ of the pretrained foundation model. The parameters are assumed to remain fixed during test-time computation. \\ $\theta$ & Model parameters & Parameters of the pretrained foundation model that encode $K_{\theta}$. \\ $K_{\mathrm{ext}}$ & External knowledge & Persistent, non-parametric knowledge available to the system, such as retrieval corpora, databases, tools, APIs, or external memory. \\ $K_{\mathrm{mem}}^{t}$ & Session-level memory & Non-persistent or session-specific knowledge available at inference step $t$, including the task input, prompts, demonstrations, previous outputs, and intermediate states. \\ $B_t$ & Effective background knowledge & The combined background knowledge available at step $t$: \[ B_t = K_{\theta} \cup K_{\mathrm{ext}} \cup K_{\mathrm{mem}}^{t}. \] \\ $x$ & Task input & The input supplied to the system. It is treated as part of the session-level memory and, consequently, part of $B_t$. \\ $y_t$ & System output & The task-facing output produced at step $t$. The final output is $y_T=g(S_T)$. \\ $u_t$ & Epistemic status & A confidence, uncertainty, provenance, warrant, or other application-dependent epistemic quantity associated with the knowledge available at step $t$. \\ $S_t$ & Knowledge state & The inferential knowledge state at step $t$, defined conceptually as $S_t=(B_t,u_t)$. \\ $S_{0:T}$ & State trajectory & The sequence of knowledge states $(S_0,S_1,\ldots,S_T)$ generated during inference. \\ $C_t$ & Working context & The visible working context and control state supplied to the model at step $t$, including instructions, demonstrations, and intermediate reasoning context. \\ $p_{\mathrm{sys}}$ & System prompt & A system-level instruction inserted into the working context. \\ $p_{\mathrm{inst}}$ & Task instruction & An instruction that specializes the model's general knowledge toward the current task or goal. \\ 
\addlinespace[5pt] \multicolumn{3}{l}{ \textbf{Goals and task-relevant variables} }\\ \addlinespace[2pt] $G$ & Global goal & The task-level objective controlling the choice of transmutations and the desired inference outcome. \\ $G_t$ & Intermediate sub-goal & The goal or intent governing the state transition at inference step $t$. It may remain fixed or evolve as new information is acquired. \\ $G_{0:T}$ & Sub-goal trajectory & The complete sequence of intermediate goals, $(G_0,G_1,\ldots,G_T)$. \\ $G_{0:t}$ & Sub-goal history & The sequence of sub-goals up to and including step $t$. \\ $\Omega_G$ & Goal-relevant latent variable & The application-dependent quantity that the system must infer or preserve. \\ $P(G=1\mid S_t)$ & Goal-satisfaction probability & The probability that the current knowledge state satisfies the global goal. This is one possible probabilistic measure of goal satisfaction. \\ $\Delta_G(S_t,S_{t+1})$ & Goal improvement & An application-dependent measure of the change in goal satisfaction between consecutive knowledge states. \\ $g(\cdot)$ & Task head or decoder & The function that maps the final knowledge state to the task output, $y_T=g(S_T)$. \\ 
\addlinespace[5pt] \multicolumn{3}{l}{ \textbf{Transmutations and inference trajectories} }\\ \addlinespace[2pt] $\tau_j$ & Transmutation & The $j$th semantic knowledge-transformation operator, acting as $\tau_j:S_t\rightarrow S_{t+1}$. \\ $\tau_t$ & Selected transmutation & The transmutation applied at inference step $t$. \\ $\mathcal{T}_{\mathrm{ITL}}$ & Transmutation set & The set of admissible classical ITL transmutations. \\ $\Pi$ & Transmutation program & An ordered sequence of transmutations, $\Pi=(\tau_0,\ldots,\tau_{T-1})$, defining a complete inference-time computation. \\ $\Pi^\star$ & Optimal program & A transmutation program selected to maximize expected goal utility while accounting for inference-time cost. \\ $T$ & Trajectory length & The number of state transitions or transmutations in an inference trajectory. The trajectory contains $T+1$ states. \\ $P_{\tau_t}$ & Transition kernel & The stochastic state-transition kernel associated with transmutation $\tau_t$. The state evolves according to \[ S_{t+1}\sim P_{\tau_t}(\cdot\mid S_t,Z_t,K_{\theta},G). \] \\ $\pi_{\theta^\star} (\tau_j\mid S_t,G)$ & Transmutation policy & The model-induced probability of selecting transmutation $\tau_j$ given the current state and goal. \\ $P_{\theta^\star} (S_{t+1}\mid S_t,K_{\theta},G)$ & Model transition distribution & The model's implicit distribution over the next knowledge state, expressible as a mixture over admissible transmutation kernels. \\ $\operatorname{Cost}(\Pi)$ & Program cost & An aggregate measure of the inference-time resources consumed by transmutation program $\Pi$. \\ 
\addlinespace[5pt] \multicolumn{3}{l}{ \textbf{Side information acquired during inference} }\\ \addlinespace[2pt] $Z_t$ & Acquired side information & New information entering the inference system at step $t$: \[ Z_t = \big( E_t^{\mathrm{retr}}, O_t^{\mathrm{tool}}, V_t^{\mathrm{ver}}, O_t^{\mathrm{env}}, H_t^{\mathrm{human}} \big). \] \\ $Z_{0:T-1}$ & Side-information trajectory & The sequence of side-information variables acquired across the $T$ state transitions. \\ $E_t^{\mathrm{retr}}$ & Retrieved evidence & Information obtained from document retrieval, databases, search systems, or other external knowledge sources at step $t$. \\ $O_t^{\mathrm{tool}}$ & Tool observation & The output returned by an API, function, executable program, or other external tool at step $t$. \\ $V_t^{\mathrm{ver}}$ & Verifier output & Feedback supplied by an external checker, critic, evaluator, formal verifier, or consistency mechanism. \\ $O_t^{\mathrm{env}}$ & Environment observation & Feedback obtained through interaction with an external environment. \\ $H_t^{\mathrm{human}}$ & Human feedback & Information supplied by a user or human supervisor during the inference trajectory. \\ $\varnothing$ & No side information & The value $Z_t=\varnothing$ indicates that the step performs only an internal transmutation over information already available to the system. \\ 
\addlinespace[5pt] \multicolumn{3}{l}{ \textbf{Full system transcript} }\\ \addlinespace[2pt] $\mathcal{X}_T$ & Full inference transcript & The complete record of the inference procedure: \[ \mathcal{X}_T = \big( S_{0:T}, \tau_{0:T-1}, Z_{0:T-1}, H_{0:T}^{\theta}, Q_{0:T}, A_{0:T}, O_{0:T}, F_{0:T}, \Gamma_{0:T} \big). \] \\ $\tau_{0:T-1}$ & Transmutation trajectory & The sequence of transmutations selected during the inference process. \\ $H_{0:T}^{\theta}$ & Activation trajectory & Model activation or hidden-state information generated by the parametric model across the inference trajectory. \\ $Q_{0:T}$ & Query trajectory & The sequence of retrieval queries, tool queries, or other information-seeking requests issued by the system. \\ $A_{0:T}$ & Action trajectory & The sequence of actions selected or executed by the system. \\ $O_{0:T}$ & Observation trajectory & The sequence of observations returned by tools, environments, or other external interactions. \\ $F_{0:T}$ & Search-frontier trajectory & The candidate branches, hypotheses, states, or plans maintained during search. \\ $\Gamma_{0:T}$ & Epistemic-status trajectory & The sequence of confidence, uncertainty, provenance, verification, or other epistemic-status quantities maintained during inference. \\ 
\addlinespace[5pt] \multicolumn{3}{l}{ \textbf{Information-theoretic quantities} }\\ \addlinespace[2pt] $I(X;Y)$ & Mutual information & The mutual information between random variables $X$ and $Y$. \\ $I(X;Y\mid W)$ & Conditional mutual information & The mutual information between $X$ and $Y$ conditioned on $W$. \\ $\mathcal{L}_{\mathrm{IB}}$ & Classical IB objective & The classical information-bottleneck Lagrangian, $I(X;Z)-\beta I(Z;Y)$. \\ $\mathcal{L}_{\mathrm{SysIB}}$ & System-level IB objective & The terminal information-bottleneck objective defined over the final state and full inference transcript: \[ \mathcal{L}_{\mathrm{SysIB}} = I(S_T;\mathcal{X}_T\mid K_{\theta},G) - \beta I(S_T;\Omega_G\mid K_{\theta},G) + \lambda_Z C_Z + \lambda_{\Pi}C_{\Pi}. \] \\ $I(S_T;\mathcal{X}_T \mid K_{\theta},G)$ & Terminal compression term & The information about the complete inference transcript retained in the final state. Minimizing this term discourages retention of task-irrelevant trajectory information. \\ $I(S_T;\Omega_G \mid K_{\theta},G)$ & Terminal relevance term & The goal-relevant information preserved in the final state. \\ $I(\Omega_G;Z_t \mid S_t,K_{\theta},G)$ & Incremental information gain & The additional goal-relevant information introduced by side information $Z_t$ at inference step $t$. \\ $\beta$ & IB trade-off coefficient & A nonnegative coefficient controlling the trade-off between compression and preservation of goal-relevant information. \\ $\lambda_Z$ & Acquisition-cost coefficient & A nonnegative coefficient controlling the weight assigned to external information-acquisition cost. \\ $\lambda_{\Pi}$ & Program-cost coefficient & A nonnegative coefficient controlling the weight assigned to transmutation-program cost. \\ $\lambda'$ & Compression coefficient & The weight assigned to transcript compression in the equivalent maximization form of the system-level objective. The prime distinguishes this coefficient from $\lambda_Z$ and $\lambda_{\Pi}$. \\ $\lambda_t$ & Step-wise transmutation-cost coefficient & The weight assigned to the expected cost of executing transmutation $\tau_t$ in the maximization form of the objective. \\ $\mu_t$ & Step-wise acquisition-cost coefficient & The weight assigned to the expected cost of acquiring side information $Z_t$ in the maximization form of the objective. \\ 
\addlinespace[5pt] \multicolumn{3}{l}{ \textbf{Inference-time costs} }\\ \addlinespace[2pt] $c_Z(Z_t)$ & Step-wise acquisition cost & The cost of acquiring side information at step $t$, such as costs associated with retrieval, tool use, verification, or environment interaction. \\ $C_Z$ & Total acquisition cost & The cumulative side-information cost: \[ C_Z=\sum_{t=0}^{T-1}c_Z(Z_t). \] \\ $c_{\tau}(\tau_t)$ & Step-wise transmutation cost & The computational or resource cost of executing transmutation $\tau_t$. \\ $C_{\Pi}$ & Total program cost & The cumulative transmutation-program cost: \[ C_{\Pi} = \sum_{t=0}^{T-1}c_{\tau}(\tau_t). \] It may measure the number, depth, latency, token cost, or diversity of transmutations. \\ $\mathbb{E}[\cdot]$ & Expectation & Expectation with respect to the stochastic transmutation policy, transition kernels, acquired information, or induced trajectory. \\  \end{longtable} \endgroup



\end{document}